\pdfoutput=1

\documentclass[10pt,twocolumn,letterpaper]{article}

\usepackage[pagenumbers]{cvpr}      %

\newcommand*{\inparagraph}[1]{\noindent\textbf{#1}\hspace{0.5em}}

\usepackage{microtype}
\usepackage{makecell}
\usepackage{bm}
\usepackage{placeins}

\definecolor{cvprblue}{rgb}{0.21,0.49,0.74}
\usepackage[pagebackref,breaklinks,colorlinks,allcolors=cvprblue]{hyperref}

\def\paperID{531} %
\def\confName{3DV\xspace}
\def\confYear{2027\xspace}

\title{Joint Global Camera Calibration and\\
Gravity Refinement from Learned Priors}

\author{Daniil Sinitsyn$^{1,2}$\thanks{Equal contribution.}, Sergei Solonets$^{1,2}$\footnotemark[1],  Daniel Cremers$^{1,2}$\\
$^1$Technical University of Munich, $^2$Munich Center for Machine Learning\\
{\tt\small daniil.sinitsyn@tum.de, S.Solonets@tum.de, cremers@tum.de}
}

\begin{document}
\maketitle
\begin{figure*}[t]
  \centering
  \includegraphics[width=\textwidth]{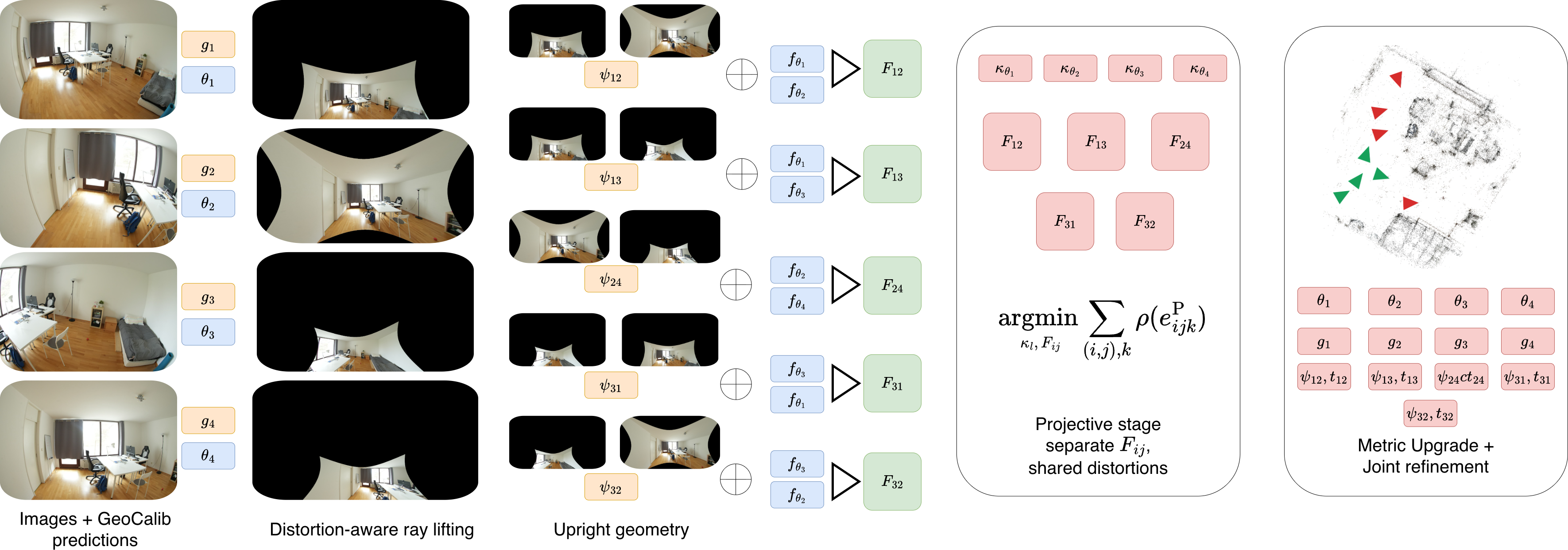}
  \caption{\textbf{Method overview.} Single-image calibration and gravity
  estimates initialize gravity-aware pair verification.  We then jointly
  estimate group-shared radial shape and edge-specific fundamental matrices,
  obtain focal hypotheses by two-view self-calibration, perform a
  gravity-constrained Euclidean upgrade, and
  refine calibration, gravity, yaw, and translation direction in the pixel
  domain.  The resulting geometry initializes downstream SfM without optimizing
  feature tracks or 3D points.}
  \label{fig:overview}
\end{figure*}

\begin{abstract}
Global structure-from-motion relies on accurate camera calibration and
orientation priors, yet these are often unavailable or unreliable for legacy
imagery, wide-angle sequences, and multi-camera captures.  This is especially damaging
for global pipelines: they average many pairwise motions at once, so a shared
calibration bias can affect every edge incident to the same camera group.
In these collections single-image predictions need not be consistent across
overlapping views.
We address this gap with a structure-free front-end that enforces consistency
among calibration, gravity, and relative pose before an SfM mapper builds tracks
or triangulates points.  The key ambiguity is that focal length and radial distortion
can explain similar image-radius changes.  Separating projective radial shape
from Euclidean focal scale improves conditioning, while gravity reduces metric
relative rotation to yaw and provides an uncertainty-weighted prior rather than a
hard constraint.  Scene scale, rig extrinsics, and absolute camera positions
remain downstream reconstruction tasks.
Across six datasets covering perspective, fisheye,
and multi-camera imagery, it reduces GeoCalib's gravity inconsistency by
$46$--$77\%$, attains the lowest full-model calibration error on five datasets,
and improves incremental, global, and gravity-aligned SfM. 
\end{abstract}

\section{Introduction}
\label{sec:introduction}

Camera calibration and gravity estimates are valuable priors for
structure-from-motion (SfM).  Accurate intrinsics convert projective pairwise
geometry into Euclidean relative pose, while gravity reduces a general
three-degree-of-freedom rotation to a single yaw angle.  These priors are especially
important in global pipelines, which commit early to many pairwise motions
before motion averaging and bundle adjustment
~\cite{pan2024glomap,wang2024vggsfm,brynte2024gasfm,elflein2025light3r}.  A
calibration bias shared by one camera group then affects geometry of many image pairs
simultaneously, so the global solution averages geometrically consistent but
biased pairwise motions.

The image collections for which global processing is most attractive often lack
these priors.  Unordered legacy imagery may have missing or stale metadata,
wide-angle and fisheye sequences exhibit strong radial distortion, and
multi-camera captures may mix several optics.  Single-image calibration and
gravity predictors are useful in this regime, but their independent estimates
need not be mutually consistent across overlapping views.  Estimating
collection-consistent calibration and gravity directions before reconstruction
can prevent a mapper from averaging systematically biased relative poses.

This failure mode is less severe for incremental reconstruction.  An
incremental mapper can revise intrinsics as its model grows, while a global
mapper must build a compatible pairwise graph before the global solution.
Collection-level calibration is therefore particularly valuable before global
averaging, while still providing a useful seed for incremental SfM.

Existing approaches leave a gap at this pre-reconstruction stage.  Classical
SfM refines intrinsics only while reconstructing scene and motion, including
with non-parametric or learned camera models
~\cite{schoenberger2016sfm,lindenberger2021pixsfm,wang2025gensfm,
dalcin2025anymap}.  Projective calibration can estimate radial distortion
before reconstruction, but cannot determine focal scale by itself
~\cite{sinitsyn2025prada}.  Single-image networks predict calibration and
gravity without image overlap, but do not enforce collection-level agreement
~\cite{jin2023perspective,veicht2024geocalib,tirado2025anycalib}.
Gravity-aligned rotation averaging assumes that calibration and gravity are
already reliable~\cite{pan2024gravity}.  What is missing is a front-end that
uses image overlap to make calibration, gravity, and pairwise motion mutually
consistent before tracks, points, and camera positions exist.

The key observation is that the focal-distortion ambiguity is better handled in
stages.  Focal length and radial distortion can explain similar changes in
image radius, so estimating them jointly from weak initialization is poorly
conditioned.  We first estimate radial shape in a projective gauge, then recover
Euclidean focal scale and gravity-constrained relative motion, and finally
refine all quantities against the original correspondences.  Learned gravity is
used as an uncertainty-weighted image-wise prior, not as a hard constraint.

Our front-end works directly with tentative pairwise correspondences,
calibration-group labels where the dataset provides them, and per-image
calibration and gravity predictions, as summarized in \Cref{fig:overview}.  It
outputs group camera models, per-image gravity directions, and pairwise motions
for generic or gravity-aligned SfM.
Absolute camera positions, rig extrinsics, baseline magnitudes, scene scale,
feature tracks, and 3D points remain the responsibility of the downstream
mapper.

The paper makes two contributions.  First, it introduces a structure-free
front-end for enforcing consistency among group-shared calibration, per-image
gravity directions, and pairwise motion before reconstruction.  Second, it manages the
focal--distortion ambiguity with a staged projective-to-Euclidean formulation
that stabilizes pairwise geometry before global averaging.  We validate both as
initialization for incremental, global, and gravity-aligned SfM across six
datasets covering perspective, fisheye, and multi-camera imagery.  As one
illustration, replacing GLOMAP's native
initialization with our estimates lowers its median ATE on TUM-VI from $21.40$
to $0.15$ percent of scene diameter.  Code is available at
\url{https://github.com/DaniilSinitsyn/gravity_averaging}.

\section{Related Work}
\label{sec:related_work}

\inparagraph{Minimal two-view solvers.} Minimal solvers generate geometric hypotheses for robust two-view
verification, with formulations determined by the available calibration,
gravity, and distortion constraints
~\cite{Hartley:2003:MVG:861369,fitzgibbon2001simultaneous,
kukelova2008F9A,Kukelova2015F10,KukelovaKSP17}.  They may estimate relative
pose alone, an unconstrained fundamental matrix, or relative pose jointly with
camera parameters.  With unknown radial distortion, F10 estimates a fundamental
matrix and one division-model coefficient per camera from ten correspondences
~\cite{Kukelova2015F10}.  Nine-point variants solve the same two-sided problem
~\cite{Byrod2008F9,kukelova2008F9A}.  The F10 study reports that its ten-point
formulation is both faster and more accurate than these nine-point alternatives
~\cite{Kukelova2015F10}.  When both cameras are calibrated and their
gravity directions are known, relative rotation reduces to yaw and three
correspondences suffice for upright relative pose~\cite{kalantari2011upright}.
We use this classical three-point solver through its PoseLib implementation
~\cite{larsson2020poselib}.  COLMAP instead uses classical five- and seven-point
solvers~\cite{1288525,Hartley:2003:MVG:861369}.  PRaDA initializes projective
calibration averaging from F10 radial hypotheses~\cite{sinitsyn2025prada},
whereas our verification uses the upright solver before calibration and motion
are refined over the view graph.  More expressive minimal problems generally
require larger samples, which lowers the probability of drawing an all-inlier
sample during robust estimation~\cite{Hartley:2003:MVG:861369}.

\inparagraph{Geometric self-calibration.} Classical self-calibration recovers Euclidean intrinsics from projective
multi-view geometry~\cite{Hartley:2003:MVG:861369}.  Radial two-view solvers
include Fitzgibbon's 9-point formulation~\cite{fitzgibbon2001simultaneous}.
Their estimates are sensitive to correspondence coverage, weak baselines, and
critical motions.  Calibration can instead be coupled to reconstruction in
COLMAP and GLOMAP, learned video optimization, or a non-parametric camera model
~\cite{schoenberger2016sfm,pan2024glomap,hagemann2023droidCalib,
wang2025gensfm,dalcin2025anymap}.  This supplies more constraints, but depends
on viable scene and motion estimates.  Calibration-free and projective SfM
defer the Euclidean upgrade, at the cost of tracks or stronger view
configurations~\cite{larsson2020calibration,kasten2019gpsfm}.  Four-view radial
geometry can recover metric structure with unknown focal length and distortion,
including a reduced upright-camera case, but requires accurate four-view
correspondences~\cite{hruby2023fourview}.  Pairwise focal recovery from a
fundamental matrix is classical but unstable near common critical
configurations.  Robust constrained optimization improves this step
~\cite{Hartley:2003:MVG:861369,kocur2024robust}.  Projective Radial
Distortion Averaging (PRaDA)~\cite{sinitsyn2025prada} instead aggregates two-view radial models in
projective space, deliberately factoring out focal length and metric
motion.  Our formulation retains this separation of
radial shape from focal scale.  Closest to our structure-free setting, Solonets et
al.~\cite{solonets2026global} jointly average focal length and radial distortion
from radial fundamental matrices by measuring distance to the essential-matrix
manifold.  Their formulation does not refine per-image gravity or use it in the
metric upgrade.  We couple these quantities while likewise avoiding tracks and
3D structure.

\inparagraph{Learned camera calibration.} Single-view calibration has progressed from direct parameter regression and
line-based transformers to dense perspective fields
~\cite{lopez2019deepcalib,lee2021ctrlc,jin2023perspective}.
GeoCalib predicts a dense perspective field and fits focal length, distortion,
and gravity by geometric optimization~\cite{veicht2024geocalib}.  AnyCalib
instead regresses a model-independent ray field and recovers several projection
families, including pinhole, Brown--Conrady, and Kannala--Brandt
models~\cite{tirado2025anycalib}.  Such methods work without image overlap and
provide valuable initialization, but single-view estimates do not impose a
group-shared camera model or use pairwise geometry to refine gravity.
AnyCam predicts poses and intrinsics from
dynamic video in a feed-forward model~\cite{wimbauer2025anycam}, while
DROID-Calib embeds intrinsic optimization in a learned dense visual SLAM
system~\cite{hagemann2023droidCalib}.  We focus instead on an unordered,
structure-free front-end that can initialize different mappers.

\inparagraph{Learned and hybrid reconstruction.} Learning-based components now appear at several stages of reconstruction.  Systems that
retain an explicit geometric back end learn featuremetric refinement,
detector-free matches, graph-based camera inference, or dense tracks
~\cite{lindenberger2021pixsfm,he2024detectorfree,brynte2024gasfm,
wang2024vggsfm,lee2025densesfm}.  A second family predicts depth, scene
coordinates, point maps, or cameras directly
~\cite{teed2021droidslam,smith2025flowmap,brachmann2024acezero,
wang2024dust3r,leroy2024mast3r,murai2025mast3rslam,wang2025spann3r,
yang2025fast3r,elflein2025light3r,cabon2025mustr,tang2025mvdust3r,
liu2025slam3r,wang2025vggt,zhao2025diffusionsfm,wang2025cut3r,wang2025pi3}.
Pow3R accepts camera and scene priors, and Reloc3r predicts relative poses for
subsequent motion averaging~\cite{jang2025pow3r,dong2025reloc3r}.  Recent
hybrids instead inject monocular or learned geometry into classical SfM
~\cite{pataki2025mpsfm,pan2026gluemap,pataki2026vidmap}.  These methods address
the complete reconstruction problem.  We isolate the camera model and gravity
field before reconstruction and leave 3D structure to the downstream mapper.

\inparagraph{Gravity-aligned global SfM.} GLOMAP combines robust pairwise geometry, rotation averaging, and global
positioning~\cite{pan2024glomap}.  Given gravity directions, gravity-aware
two-view solvers reduce relative rotation to one degree of freedom and can also
recover an unknown focal length
~\cite{ding2021gravity,ding2022smartphone}.  Gravity-aligned rotation averaging
then solves a one-dimensional circular problem, and Pan et al. also refine noisy
verticals during averaging~\cite{pan2024gravity}.  These methods assume an
external camera model and use gravity in relative pose or the rotation back end.
Here, corrected camera-frame gravity also enters radial/focal self-calibration
and the projective-to-Euclidean upgrade.

\section{Method}
\label{sec:method}

\subsection{Problem setup and motivation}
\label{sec:method_overview}

The input is a set of images, pairwise correspondences on an initial
view graph $\mathcal P_0$, and a calibration-group assignment $\gamma(i)$ for
each image (physical camera id).  Dataset camera labels define the groups when available.
Otherwise, each image has its own group.  Images in group $c$ share
$\bm\theta_c=(f_c,\mathbf c_c,\kappa_{c,1:M})$, containing focal scale,
principal point, and radial distortion coefficients.  Each image is assigned a gravity
direction $\mathbf g_i$, initialized from GeoCalib's learned prediction
$\bar{\mathbf g}_i$, and each verified pair of images $(i,j)$ is assigned a yaw angle
$\psi_{ij}$ and unit translation direction $\bm{\tau}_{ij}$ as a relative pose.  GeoCalib
~\cite{veicht2024geocalib} also provides a per-image gravity covariance
$\Sigma_i$, obtained by propagating uncertainty through its internal geometric
optimization.

We call this module a front-end because it estimates the image-level and
pairwise inputs an SfM mapper consumes, leaving track construction,
triangulation, and global reconstruction to that mapper.  It outputs a verified
pair graph, grouped calibrations, per-image gravity directions, relative rotations, and
translation directions, and estimates no feature tracks, 3D points, absolute
positions, rig extrinsics, baseline magnitudes, or scene scale.  Here,
\emph{Euclidean} means calibrated rays, relative rotations, and translation
directions, not a globally scaled reconstruction.

The pipeline consists of verification, projective radial calibration, Euclidean
upgrade, and joint refinement, following
\begin{equation}
F_{ij}\;\rightarrow\;\hat f_c\;\rightarrow\;E_{ij}
\;\rightarrow\;(\psi_{ij},\bm{\tau}_{ij},\mathbf g_i,\mathbf g_j,
\bm\theta_{\gamma(i)},\bm\theta_{\gamma(j)}).
\label{eq:pipeline}
\end{equation}
Stage I fixes focal scale, principal point, and gravity while jointly estimating
group-shared radial shape and an edge-specific fundamental matrix.  Stage II
fixes gravity while recovering group focal scale, yaw, and translation
direction.  Stage III releases calibration, gravity, and relative motion against
the original correspondences.  Learned calibration provides the group
initialization and focal fallback, while learned gravity remains an
uncertainty-weighted prior.

Focal length and radial distortion both change how image radius maps to ray
direction, so estimating them jointly from the outset is poorly
conditioned~\cite{tordoff2004impact,fitzgibbon2001simultaneous}: a single joint
stage settles $70\%$ above the GeoCalib focal, and fixing the focal moves $80$
pixels of error onto the principal point.  As in PRaDA~\cite{sinitsyn2025prada},
we therefore separate projective radial shape from Euclidean focal scale.  Gravity is used in three places: it enables upright pair
verification, reduces relative rotation to yaw, and becomes a
covariance-weighted learned prior during final per-image gravity refinement.

\subsection{Camera and gravity parameterization}
\label{sec:preliminaries}

\inparagraph{Camera model.}
Pixel $\mathbf p=(u,v)^\top$ is lifted by an even-power polynomial-division model,
\begin{equation}
\begin{aligned}
\pi^{-1}(\mathbf p;\bm\theta)
&=\begin{bmatrix}x&y&z\end{bmatrix}^{\!\top},\qquad
(x,y)=\tfrac{1}{s}(\mathbf p-\mathbf c),\\
z&=f+\textstyle\sum_{m=1}^{M}\kappa_m r^{2m},\qquad
r^2=x^2+y^2,
\end{aligned}
\label{eq:model}
\end{equation}
where $s=\max(w,h)$ for image width $w$ and height $h$.  The pixel and
principal point are in pixels, while $x,y,f$, and $\kappa_m$ are expressed in
the normalized coordinate system induced by the maximum image dimension $s$.
The ray is homogeneous and need not have unit norm.  We use $M=4$ in all
experiments, covering perspective and strongly distorted fisheye cameras.

The Sampson residual is a first-order approximation to the minimum geometric
correction of the two matched image points under the epipolar constraint
~\cite{Hartley:2003:MVG:861369,rydell2024revisiting,sinitsyn2025prada}.
Evaluating it in pixels requires the analytic ray Jacobian
\begin{equation}
\begin{aligned}
J(\mathbf p;\bm\theta)
&=\frac{\partial\pi^{-1}}{\partial\mathbf p}
=\frac{1}{s}\begin{bmatrix}1&0\\0&1\\ax&ay\end{bmatrix},\\
a&=\sum_{m=1}^{M}2m\kappa_m(r^2)^{m-1}.
\end{aligned}
\label{eq:ray_jacobian}
\end{equation}
The derivative of $z$ maps distorted-pixel perturbations to ray perturbations,
so the first-order epipolar residuals approximate pixel error.

\inparagraph{Gravity parameterization.}
Each image has its own gravity-direction variable.  No shared world-frame gravity or
common-frame consistency penalty is introduced.  Let
$\mathbf e_y=(0,1,0)^\top$.  The shortest-arc alignment rotation is
\begin{equation}
U(\mathbf g)=I+[\mathbf v]_\times+
\frac{[\mathbf v]_\times^2}{1+\eta},\quad
\mathbf v=\mathbf g\times\mathbf e_y,\quad \eta=\mathbf g^\top\mathbf e_y.
\label{eq:gravity_alignment}
\end{equation}
This chart is valid for $\mathbf g^\top\mathbf e_y>-1$.  We choose the initial
hemisphere so that the learned estimates are initialized away from the
antipodal singularity.  Once
both cameras are gravity-aligned, their relative rotation has only yaw
$\psi_{ij}$:
\begin{equation}
R_{ij}=U(\mathbf g_j)^\top R_y(\psi_{ij})U(\mathbf g_i).
\label{eq:gravity_rotation}
\end{equation}
Thus gravity removes pitch and roll without constraining translation.

\subsection{Initialization and pair verification}
\label{sec:initialization_verification}

\textbf{Goal:} turn $\mathcal P_0$ into a reliable view graph.
We initialize each calibration group by the componentwise median of its
GeoCalib camera parameters.  Each group's median focal $f_c^{\rm P}$ and
principal point are held fixed in the projective stage.

For each pair in $\mathcal P_0$, PoseLib's upright three-point solver
~\cite{kalantari2011upright,larsson2020poselib} uses the current calibration
and fixed GeoCalib gravity estimates to estimate $\psi_{ij}$ and
$\bm{\tau}_{ij}$ in the gravity-aligned target frame.  MSAC~\cite{torr2000mlesac}, local refinement,
and inlier reselection remove weak or gravity-inconsistent pairs, leaving the
verified graph $\mathcal P$.

\subsection{Stage I: Projective radial calibration}
\label{sec:projective_radial_calibration}

\textbf{Goal:} estimate group-shared radial shape and edge-specific projective
epipolar geometry at a fixed focal gauge.
Following PRaDA~\cite{sinitsyn2025prada}, we divide out the fixed focal scale
and optimize radial shape through the projective ratios $\kappa_m/f$:
\begin{equation}
\begin{aligned}
\widetilde{\mathbf r}(\mathbf p;\bm\theta)
&=\operatorname{diag}(1,1,1/f)\,\pi^{-1}(\mathbf p;\bm\theta)\\
&=\begin{bmatrix}x&y&1+\sum_m\frac{\kappa_m}{f}r^{2m}\end{bmatrix}^{\!\top}.
\end{aligned}
\label{eq:distortion_ray}
\end{equation}
The Jacobian $\widetilde J$ is obtained from \cref{eq:ray_jacobian} by
dividing its last row by $f$.

For each $(i,j)\in\mathcal P$, we optimize fundamental matrices as
$F_{ij}=Q_{ij}\operatorname{diag}(\cos\beta_{ij},\sin\beta_{ij},0)V_{ij}^\top$,
where $(\cos\beta_{ij},\sin\beta_{ij})$ is optimized as a point on $S^1$ and
$Q_{ij},V_{ij}\in SO(3)$.  This seven-parameter form enforces rank two and
$\|F_{ij}\|_F=1$ constraints.  For correspondence $k$, let
$a_{ijk}=\widetilde{\mathbf r}_{j,k}^{\top}F_{ij}
\widetilde{\mathbf r}_{i,k}$.  The projective Sampson residual is
\begin{equation}
e^{\rm P}_{ijk}=\frac{a_{ijk}}
{\sqrt{\|\widetilde{\mathbf r}_{j,k}^{\top}F_{ij}\widetilde J_{i,k}\|_2^2+
\|(F_{ij}\widetilde{\mathbf r}_{i,k})^\top\widetilde J_{j,k}\|_2^2}}.
\label{eq:projective_sampson}
\end{equation}
We minimize $\sum_{(i,j),k}\rho(e^{\rm P}_{ijk})$ with a Cauchy loss.  All
edges incident to group $c$ jointly constrain the same $\kappa_{c,1:M}$, while
each edge retains its own $F_{ij}$.

\subsection{Stage II: Euclidean upgrade}
\label{sec:euclidean_upgrade}

\textbf{Goal:} recover metric focal scale and relative motion, with gravity
held fixed.

\inparagraph{Focal-scale recovery.} For every
$F_{ij}$, two-view self-calibration gives focal hypotheses
$(f_i^{(ij)},f_j^{(ij)})$~\cite{Hartley:2003:MVG:861369}.  We use the standard
Hartley decomposition with centered principal points and square pixels,
applied symmetrically to obtain one hypothesis per image in image pair.  Invalid
hypotheses are discarded, and remaining estimates in each calibration group
are median-pooled to obtain $\hat f_c$.  If a group has no valid hypothesis, we
use its median GeoCalib focal prediction and joint refinement still proceeds.

Let $f_c^{\rm P}$ be the fixed projective focal scale and
$\kappa^{\rm P}_{c,m}$ the coefficient estimated at that scale.  We change
Euclidean focal scale while preserving the Stage I radial mapping by
\begin{equation}
\begin{aligned}
\alpha_c&=\hat f_c/f_c^{\rm P},\qquad f_c\leftarrow\hat f_c,
\kappa_{c,m}&\leftarrow\alpha_c\kappa^{\rm P}_{c,m}.
\end{aligned}
\label{eq:camera_rescale}
\end{equation}
This preserves $\kappa_{c,m}/f_c$.  Median pooling limits unstable two-view
decompositions from weak baselines and near-critical motion.

\inparagraph{Gravity-constrained relative motion initialization.} We convert each optimized projective matrix into a calibrated data matrix:
\begin{equation}
E^{\rm data}_{ij}=K_{\gamma(j)}^{\top}F_{ij}K_{\gamma(i)},\qquad
K_c=\operatorname{diag}(f_c,f_c,1).
\label{eq:F2E}
\end{equation}
This matrix is generally not an exact essential matrix.  We therefore fit the
gravity-constrained essential matrix $E_{ij}$ to it.
Let $\mathbf t^{\rm cam}_{ij}$
be translation in the target-camera frame. We optimize
$\bm{\tau}_{ij}=U(\mathbf g_j)\mathbf t^{\rm cam}_{ij}$ in the gravity-aligned
target frame, as it simplifies derivatives.  Using
$[U^\top\bm{\tau}]_\times U^\top=U^\top[\bm{\tau}]_\times$ with
\cref{eq:gravity_rotation},
\begin{equation}
E_{ij}=U(\mathbf g_j)^{\top}[\bm{\tau}_{ij}]_\times
R_y(\psi_{ij})U(\mathbf g_i),\qquad \|\bm{\tau}_{ij}\|=1.
\label{eq:Ebuilt}
\end{equation}
Both matrices are normalized to Frobenius norm $\sqrt2$.  With gravity fixed,
we optimize focal scales and relative motions using
\begin{equation}
\sum_{(i,j)\in\mathcal P}\min_{q\in\{-1,1\}}
\|E_{ij}-qE^{\rm data}_{ij}\|_F^2.
\label{eq:essential_averaging}
\end{equation}
Normalization prevents scale shrinkage, and the sign variable accounts for the
arbitrary sign of $F_{ij}$.  As $f_c$ changes, $\kappa_{c,m}$ is rescaled to preserve
the projective radial shape in \cref{eq:distortion_ray}.  Translation sign is
selected by cheirality: an implicit triangulation~\cite{Hartley:2003:MVG:861369} solves for the displacements
$\lambda_i,\lambda_j$ along the two rays and selects the sign for which both
depths are positive, without materializing a 3D point.  This matrix loss is
used only for initialization.  Final refinement returns to correspondences and releases
gravity.

\subsection{Stage III: Joint pixel-domain refinement}
\label{sec:joint_pixel_refinement}

\textbf{Goal:} refine the complete model against the original
correspondences while optimizing cameras, relative poses, and gravity.
For correspondence $(\mathbf p_{i,k},\mathbf p_{j,k})$, define
$\mathbf r_{i,k}=\pi^{-1}(\mathbf p_{i,k};\bm\theta_{\gamma(i)})$ and
analogously for $j$.  With $C_{ijk}=\mathbf r_{j,k}^{\top}E_{ij}\mathbf r_{i,k}$,
the pixel derivatives are
\begin{equation}
\begin{aligned}
\nabla_{\mathbf p_{i,k}}C_{ijk}
  &=\mathbf r_{j,k}^{\top}E_{ij}J_{i,k},\\
\nabla_{\mathbf p_{j,k}}C_{ijk}
  &=(E_{ij}\mathbf r_{i,k})^{\top}J_{j,k}.
\end{aligned}
\label{eq:sampson_derivatives}
\end{equation}
The final Sampson residual is therefore
\begin{equation}
e^{\rm S}_{ijk}=\frac{\mathbf r_{j,k}^{\top}E_{ij}\mathbf r_{i,k}}
{\sqrt{\|\mathbf r_{j,k}^{\top}E_{ij}J_{i,k}\|_2^2+
\|(E_{ij}\mathbf r_{i,k})^\top J_{j,k}\|_2^2}}.
\label{eq:metric_sampson}
\end{equation}
Its denominator is the epipolar-constraint gradient over the four input pixel
coordinates, giving the minimum first-order pixel correction.  Unlike a matrix
distance, it preserves image-space scale and differentiates through all camera
parameters.

Let $\mathcal X$ collect $\mathbf g_i,\bm{\tau}_{ij}\in S^2$,
$\psi_{ij}\in S^1$, and camera parameters with $f_c>0$.  The second term is a
covariance-weighted prior centered on the learned gravity prediction, not ground
truth:
\begin{equation}
\begin{aligned}
\min_{\mathcal X}\quad
&\sum_{(i,j)\in\mathcal P}\sum_k\rho(e^{\rm S}_{ijk})\\[-0.2em]
&+\sum_i\|\mathbf g_i-\bar{\mathbf g}_i\|_{\Sigma_i^{-1}}^2.
\end{aligned}
\label{eq:metric}
\end{equation}
Here $\rho(e)=\log(1+e^2)$ is the unit-scale pixel Cauchy loss and
$\|\mathbf v\|_{\Sigma^{-1}}^2=\mathbf v^\top\Sigma^{-1}\mathbf v$.

\section{Experiments}
\label{sec:experiments}

We evaluate calibration and gravity directly, and measure their downstream
effect when combined with pairwise motion estimates.  Results are aggregated per dataset, except that ETH3D
rotation is split by lens family.  Ground-truth (GT) configurations are
diagnostic reference runs rather than competing methods.

\subsection{Datasets and implementation}

\inparagraph{Datasets.}\label{sec:datasets} The six benchmarks span distinct optics and capture regimes.
\textbf{EuRoC micro aerial vehicle (MAV)}~\cite{euroc} contains global-shutter aerial sequences with
moderate radial distortion and inertial ground truth.
\textbf{TUM-VI}~\cite{tumvi} provides handheld fisheye sequences with accurate
motion-capture and inertial measurements.
\textbf{ScanNet++}~\cite{scannetpp} contains high-resolution indoor fisheye
imagery with laser-scanned reference geometry.
\textbf{KITTI-360}~\cite{kitti360} supplies dual-fisheye driving sequences.
\textbf{FIORD}~\cite{fiord} combines indoor and outdoor fisheye imagery with
LiDAR ground truth.
\textbf{ETH3D}~\cite{eth3d} includes a multi-camera rig with both distorted and
perspective lenses and laser-scanned reference geometry.  Together these data
test handheld, aerial, driving, indoor, and rigid multi-camera settings.  We
evaluate all benchmark sequences rather than defining training and test
partitions, since our method is not trained on these data.

\inparagraph{Implementation details.}\label{sec:implementation} We extract COLMAP SIFT features at a maximum
image dimension of 3200 pixels.  Sequential datasets match frames within a
10-frame temporal window.  Unordered and multi-camera collections use exhaustive
matching.  Sequences are uniformly subsampled to at most 1000 images.  Our front-end replaces the matcher's two-view verification with its own upright
three-point verification.  Depending on the number of image pairs, it adds
2--10\% to the mapping time of COLMAP and 7--78\% to that of GLOMAP.
GeoCalib is run with its distorted-image weights and simple division camera
model.  Its division coefficient is converted to our normalized polynomial
parameterization, and all unused higher-order terms start at zero.  Pairwise
and global problems are optimized with Ceres.  All variants of our method use the
same four-coefficient polynomial and estimator settings.  There are no
dataset-specific calibration parameters.

\subsection{Metrics and baselines}
\label{sec:metrics}

\inparagraph{Calibration.} Direct coefficient error is not comparable across different camera-model
families because their parameters do not define the same basis or physical
quantities.  We therefore measure self-reprojection error on a uniform image grid
$\mathcal G$:
\begin{equation}
e_{\rm cal}(f)=\frac{1}{|\mathcal G|}\sum_{\mathbf x\in\mathcal G}
\left\|\pi^*\!\left(\hat\pi_f^{-1}(\mathbf x)\right)-\mathbf x\right\|_2,
\label{eq:cal_error}
\end{equation}
where $\hat\pi_f$ denotes the estimated camera model with focal length $f$, and
$\pi^*$ is the reference model.  We refer to $e_{\rm cal}(\hat f)$ as the
full-model error evaluated at the estimated focal length $\hat f$.  To discount
focal-scale mismatch, we also report the
focal-adjusted error used by
PRaDA~\cite{sinitsyn2025prada},
\begin{equation}
e_{\rm dist}=\min_f e_{\rm cal}(f).
\label{eq:dist_error}
\end{equation}
Thus $e_{\rm dist}$ is a focal-adjusted lower bound on the calibration error,
not the error of the original estimate.  Both calibration errors are reported in
pixels.

\inparagraph{Trajectory and rotation.} For absolute trajectory error (ATE), we follow common trajectory
evaluation~\cite{sturm2012evaluating} and align
estimated camera centers $\hat{\mathbf c}_i$ to their references
$\mathbf c_i^*$ by a similarity $(s,R,\mathbf t)$, and report
\begin{equation}
e_{\rm ATE}=\frac{100}{Nd}\sum_i
\|sR\hat{\mathbf c}_i+\mathbf t-\mathbf c_i^*\|_2,
\label{eq:ate}
\end{equation}
where $d$ is the scene diameter.  We report the median over scenes.  Absolute
rotation error is the median angle after removing the best global rotation
$W\in SO(3)$: $\theta_i=\angle(\hat R_iW^\top,R_i^*)$.
Here $N$ is the number of registered cameras with ground truth.  Scenes that do
not meet the evaluator's minimum-registration threshold are excluded.  ATE therefore
measures accuracy conditional on successful registration, not reconstruction
completeness.

\inparagraph{Gravity.} To separate multi-view consistency from the arbitrary world direction, we use
the reference camera rotations $R_i^*$ to transport all estimated gravity directions to
the world frame, $\mathbf w_i=(R_i^*)^\top\hat{\mathbf g}_i$, and compute their
robust spherical mean $\hat{\mathbf w}$.  The gravity-field consistency error is
\begin{equation}
e_{\rm grav}=\frac{1}{N}\sum_i
\angle\!\left(\hat{\mathbf g}_i,R_i^*\hat{\mathbf w}\right).
\label{eq:gravity_error}
\end{equation}
This metric evaluates whether the estimated gravity directions are consistent
with a single world-frame direction, independently of its global orientation.  It measures
consistency rather than absolute agreement with the physical vertical.

\inparagraph{Baselines.}\label{sec:baselines} \textbf{COLMAP}~\cite{schoenberger2016sfm} is the standard incremental SfM
baseline, while \textbf{GLOMAP}~\cite{pan2024glomap} is a recent global mapper
using generic three-degree-of-freedom (3-DoF) rotation averaging.
\textbf{Pan}~\cite{pan2024gravity} replaces that stage with gravity-aligned
one-degree-of-freedom rotation averaging.
\textbf{GeoCalib}~\cite{veicht2024geocalib} supplies single-view gravity and
calibration and also initializes our method.
\textbf{PRaDA}~\cite{sinitsyn2025prada} provides a projective radial-distortion
baseline.  All geometric methods receive the same images and SIFT feature
database.  Verification then follows the method-specific protocol described
above.  We run COLMAP and GLOMAP both in their default
self-calibrating modes and initialized by our front-end.  Pan is evaluated with
GeoCalib, our estimates, and reference calibration and gravity.
For ``+ours,'' COLMAP and GLOMAP receive our grouped calibration and relative
poses, then run native track construction and bundle adjustment.  Pan+ours
receives our calibration, refined gravity, and upright one-degree-of-freedom
relative poses.  Thus, ``+ours'' evaluates the joint estimates rather than an
individual component.

\subsection{Results}
\label{sec:results}

\begin{table}[t]
  \caption{\textbf{ATE of gravity-aligned global SfM.} Percentage of scene
  diameter, median/mean over scenes. Lower is better. ``Reference'' supplies GT
  calibration and gravity as a diagnostic initialization, not a strict lower
  bound for the non-convex mapper. Bold marks the best median in each row;
  means (grey) expose per-scene blow-ups that the median hides. Median registration
  exceeds 99\% in every cell but one across
  \cref{tab:ate_main_err,tab:ate_sfms,tab:rotation} and never falls below
  96.8\%.}
  \label{tab:ate_main_err}
  \centering
  \footnotesize
  \begin{tabular}{@{}lrrrr@{}}
    \toprule
    Dataset & \makecell{GLO-\\MAP}
     & \makecell{Pan +\\GeoCalib}
     & \makecell{Pan +\\reference}
     & \makecell{Pan\\+ ours} \\
    \midrule
    ScanNet++    & 7.37\textcolor{gray}{/12.78}  & 10.70\textcolor{gray}{/16.63} & 0.05\textcolor{gray}{/1.46}            & \textbf{0.04}\textcolor{gray}{/0.10}\\
    TUM-VI       & 21.40\textcolor{gray}{/25.97} & 20.70\textcolor{gray}{/23.82} & \textbf{0.09}\textcolor{gray}{/0.09}   & \textbf{0.09}\textcolor{gray}{/0.09}\\
    EuRoC        & 0.94\textcolor{gray}{/0.90}   & 1.01\textcolor{gray}{/1.19}   & 0.17\textcolor{gray}{/0.18}            & \textbf{0.10}\textcolor{gray}{/5.13}\\
    KITTI-360    & 25.30\textcolor{gray}{/28.34} & 22.60\textcolor{gray}{/26.44} & \textbf{20.44}\textcolor{gray}{/39.84} & 21.50\textcolor{gray}{/27.01}\\
    FIORD        & 9.72\textcolor{gray}{/13.59}  & 9.01\textcolor{gray}{/13.10}  & 0.50\textcolor{gray}{/0.50}            & \textbf{0.49}\textcolor{gray}{/0.67}\\
    ETH3D        & 2.68\textcolor{gray}{/5.54}   & 2.50\textcolor{gray}{/2.58}   & 2.32\textcolor{gray}{/40.80}           & \textbf{0.67}\textcolor{gray}{/0.71}\\
    \bottomrule
  \end{tabular}
\end{table}

\begin{table}[t]\centering\footnotesize
\caption{\textbf{ATE with generic SfM.} Percentage of scene diameter,
median/mean over scenes. Lower is better. ``+ours'' initializes the mapper with
our grouped calibration and pairwise relative poses before its native track
construction and bundle adjustment. Means expose per-scene blow-ups that the
median hides.}
  \label{tab:ate_sfms}
  \centering
\begin{tabular}{lrrrr}
\toprule
& \multicolumn{2}{c}{COLMAP} & \multicolumn{2}{c}{GLOMAP}\\
\cmidrule(lr){2-3}\cmidrule(lr){4-5}
Dataset & default & +\,ours & default & +\,ours\\
\midrule
ScanNet++ & 5.83\textcolor{gray}{/9.74} & \textbf{0.03}\textcolor{gray}{/0.06} & 7.37\textcolor{gray}{/12.78} & \textbf{0.07}\textcolor{gray}{/1.97}\\
TUM-VI & \textbf{0.10}\textcolor{gray}{/0.10} & \textbf{0.10}\textcolor{gray}{/0.10} & 21.40\textcolor{gray}{/25.97} & \textbf{0.15}\textcolor{gray}{/0.09}\\
EuRoC & \textbf{0.18}\textcolor{gray}{/0.20} & \textbf{0.18}\textcolor{gray}{/0.20} & 0.94\textcolor{gray}{/0.90} & \textbf{0.13}\textcolor{gray}{/0.14}\\
KITTI-360 & 21.68\textcolor{gray}{/22.12} & \textbf{0.46}\textcolor{gray}{/1.13} & 25.30\textcolor{gray}{/28.34} & \textbf{23.09}\textcolor{gray}{/28.26}\\
FIORD & \textbf{0.50}\textcolor{gray}{/0.41} & \textbf{0.50}\textcolor{gray}{/0.41} & 9.72\textcolor{gray}{/13.59} & \textbf{0.59}\textcolor{gray}{/0.45}\\
ETH3D & 2.67\textcolor{gray}{/2.44} & \textbf{0.05}\textcolor{gray}{/1.11} & 2.68\textcolor{gray}{/5.54} & \textbf{0.98}\textcolor{gray}{/1.71}\\
\bottomrule
\end{tabular}
\end{table}

\begin{figure*}[t]
  \centering
  \begin{subfigure}[t]{0.32\linewidth}
    \centering
    \includegraphics[width=\linewidth]{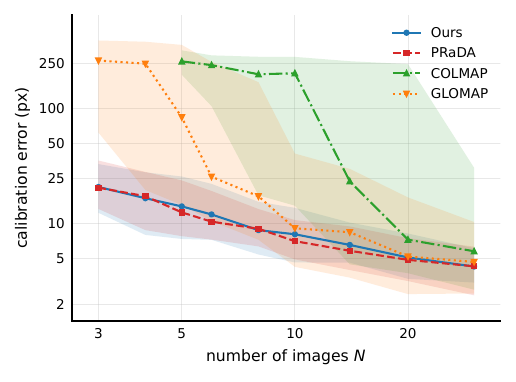}
    \caption{ScanNet++}
    \label{fig:sweep_scannetpp}
  \end{subfigure}
  \hfill
  \begin{subfigure}[t]{0.32\linewidth}
    \centering
    \includegraphics[width=\linewidth]{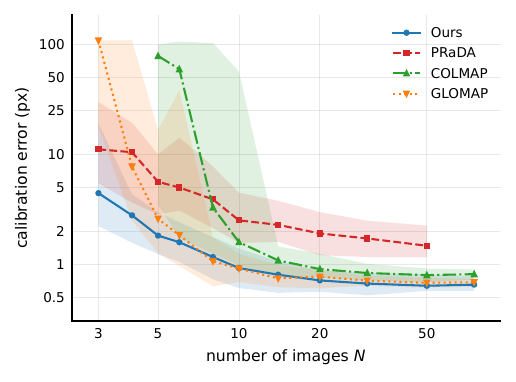}
    \caption{TUM-VI}
    \label{fig:sweep_tumvi}
  \end{subfigure}
  \hfill
  \begin{subfigure}[t]{0.32\linewidth}
    \centering
    \includegraphics[width=\linewidth]{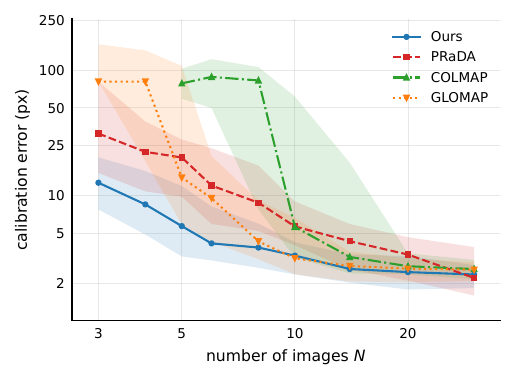}
    \caption{EuRoC}
    \label{fig:sweep_euroc}
  \end{subfigure}

  \caption{\textbf{Full-model calibration error versus image-collection size.}
  For each size $N$, we sample several random subsets of $N$ images from the
  selected sequences in each dataset. Curves and bands show the mean self-reprojection
  error $e_{\rm cal}\,\pm\,$ one standard deviation over subsets.
  With only three to five images, our method is already best or competitive on all
  three benchmarks.}
  \label{fig:calibration_sweep}
\end{figure*}

\begin{table*}[t]
  \centering
  \small
  \caption{\textbf{Absolute rotation error} (degrees) after global frame
  alignment.  The GLOMAP block compares native geometry, Pan rotation averaging
  with GeoCalib (GC), our direct initialization, and 3-DoF or Pan re-averaging
  of our estimates.  Best or tied-best result within each mapper is bold.}
  \label{tab:rotation}
  \begin{tabular}{@{}lrr|rrrrr@{}}
    \toprule
    & \multicolumn{2}{c|}{COLMAP} & \multicolumn{5}{c}{GLOMAP}\\
    \cmidrule(lr){2-3}\cmidrule(lr){4-8}
    Dataset & default & +ours & default & Pan+GC & ours & ours+3-DoF & ours+Pan\\
    \midrule
    ScanNet++ & 20.80 & \textbf{0.09} & 20.70 & 18.76 & 0.17 & 0.11 & \textbf{0.10}\\
    ETH3D (fisheye) & 15.23 & \textbf{4.69} & 19.46 & 16.42 & 4.79 & \textbf{1.95} & 2.96\\
    TUM-VI & \textbf{0.31} & \textbf{0.31} & 15.33 & 15.91 & \textbf{0.31} & \textbf{0.31} & \textbf{0.31}\\
    FIORD & \textbf{0.36} & \textbf{0.36} & 11.15 & 10.20 & 0.48 & \textbf{0.47} & 0.61\\
    EuRoC & 1.06 & \textbf{0.98} & 3.44 & 3.56 & \textbf{1.10} & 1.19 & 1.14\\
    ETH3D (perspective) & \textbf{0.05} & 0.09 & 0.31 & 0.31 & \textbf{0.05} & \textbf{0.05} & \textbf{0.05}\\
    KITTI-360 & 114.16 & \textbf{1.29} & 123.09 & 154.53 & 85.80 & 84.65 & \textbf{71.98}\\
    \bottomrule
  \end{tabular}
\end{table*}

\begin{table*}[t]
  \centering
  \begin{minipage}[t]{0.28\textwidth}
    \centering
    \captionof{table}{\textbf{Gravity-field consistency.}\\
    $e_{\rm grav}$ in degrees. Lower is better.}
    \label{tab:gravity}
    {\renewcommand{\arraystretch}{1.06}%
    \begin{tabular}{l rr}
\toprule
Dataset & GeoCalib & Ours \\
\midrule
ScanNet++ & 2.24 & \textbf{0.52} \\
TUM-VI    & 1.96 & \textbf{0.72} \\
EuRoC     & 1.68 & \textbf{0.80} \\
KITTI-360 & 3.09 & \textbf{1.67} \\
FIORD     & 2.50 & \textbf{0.99} \\
ETH3D     & 1.76 & \textbf{0.52} \\
\bottomrule
\end{tabular}
}
  \end{minipage}
  \hfill
  \begin{minipage}[t]{0.69\textwidth}
    \centering
    \captionof{table}{\textbf{Calibration accuracy.}\\
    $e_{\rm cal}/e_{\rm dist}$ in pixels. Lower is better.}
    \label{tab:calib}
    \resizebox{\linewidth}{!}{\begin{tabular}{@{}l
    r@{\;/\;}l
    r@{\;/\;}l
    r@{\;/\;}l
    r@{\;/\;}l
    r@{\;/\;}l@{}}
    \toprule
    Dataset
    & \multicolumn{2}{c}{GeoCalib}
    & \multicolumn{2}{c}{PRaDA}
    & \multicolumn{2}{c}{COLMAP}
    & \multicolumn{2}{c}{GLOMAP}
    & \multicolumn{2}{c}{Ours} \\
    \midrule
    ScanNet++
    & 65.8 & 15.9
    & 2.12 & 1.92
    & \textbf{1.01} & \textbf{0.99}
    & 4.41 & 4.39
    & 1.32 & 1.20 \\

    TUM-VI
    & 64.4 & 21.0
    & 1.09 & 1.05
    & 4.68 & 4.68
    & 5.30 & 5.29
    & \textbf{0.64} & \textbf{0.63} \\

    EuRoC
    & 35.2 & 12.8
    & 2.53 & 2.11
    & 2.51 & 2.46
    & 12.3 & 12.3
    & \textbf{1.84} & \textbf{1.84} \\

    KITTI-360
    & 46.0 & 29.6
    & 10.1 & \textbf{5.28}
    & 53.4 & 53.1
    & 84.0 & 61.5
    & \textbf{6.47} & 5.29 \\

    FIORD
    & 88.0 & 71.0
    & 69.2 & 64.8
    & 62.6 & 60.6
    & 76.5 & 76.4
    & \textbf{10.1} & \textbf{8.78} \\

    ETH3D
    & 62.3 & 3.31
    & 32.1 & 3.30
    & 58.2 & 7.86
    & 70.9 & 5.08
    & \textbf{22.7} & \textbf{1.91} \\
    \bottomrule
\end{tabular}
}
  \end{minipage}
\end{table*}

\inparagraph{Gravity-aligned global SfM.} \Cref{tab:ate_main_err} evaluates the intended use case.  Replacing GeoCalib
calibration, GeoCalib gravity, and the native pairwise initialization with our
complete collection-level front-end improves the gravity-aligned pipeline on
nearly all benchmarks.  The exception is KITTI-360, where the remaining error is
dominated by near-straight forward motion: the epipole lies near the image
centre, weakly constraining translation direction, and error accumulates along
the driving direction.
Pan+ours is best or tied on five of six datasets.  On KITTI-360, the reference
initialization remains slightly better at $20.44$ versus $21.50$.

\inparagraph{Generic SfM initialization.} The benefit transfers to mappers that do not assume gravity
(\cref{tab:ate_sfms}).  COLMAP gains most on datasets where native
self-calibration or pairwise initialization is unreliable, while already stable
sequences change little.  GLOMAP also improves broadly, but its KITTI-360 result
shows that improved calibration and pairwise initialization do not resolve every
global-positioning failure.  On ScanNet++, ``+ours'' reduces ATE from $5.83$ to
$0.03$ with COLMAP and from $7.37$ to $0.07$ with GLOMAP.  On KITTI-360,
GLOMAP improves only from $25.30$ to $23.09$.

\inparagraph{Number of images.} \Cref{fig:calibration_sweep} shows that a long sequence is not required before
shared calibration becomes useful.  The proposed refinement is already
competitive for very small collections, before conventional SfM has accumulated
enough views for reliable self-calibration.  As more views are added, the
methods generally become closer because the SfM baselines receive stronger
geometric constraints.

\inparagraph{Rotation accuracy.} \Cref{tab:rotation} separates front-end initialization from the downstream
rotation model.  The initialization mainly helps when the native reconstruction
starts from biased pairwise geometry.  Otherwise, the downstream mapper changes
little.  No GLOMAP rotation variant is uniformly best.  Gravity-aligned
averaging is most useful on datasets where the upright assumption removes a
large ambiguity, while standard 3-DoF averaging remains competitive on several
benchmarks.  COLMAP rotation error falls from $20.80^\circ$ to $0.09^\circ$ on
ScanNet++ and from $114.16^\circ$ to $1.29^\circ$ on KITTI-360, although the
best GLOMAP result on KITTI-360 remains $71.98^\circ$.

\inparagraph{Gravity and calibration.} \Cref{tab:gravity} and \cref{tab:calib} show that the front-end improves the
geometric inputs directly, not only the downstream reconstructions.  Multi-view
refinement makes the gravity field substantially more consistent across views,
but this metric measures consistency rather than absolute agreement with the
physical vertical direction.  For calibration, the full-model and
focal-adjusted errors separate two effects: the former evaluates the estimated
camera model as used by the mapper, whereas the latter estimates how much error
could be removed by refitting only focal length.  The gap between the two
therefore indicates focal-scale ambiguity, but does not identify a single
responsible parameter.  Ours has the lowest full-model error on five of six
datasets and the lowest focal-adjusted error on four.  Focal ratio error
$|\hat f-f^*|/f^*$ drops from $0.14$--$0.79$ (GeoCalib) to ${\le}0.006$ on five
datasets.  On KITTI-360 it rises ($0.457\to0.684$), as forward motion leaves
focal scale weakly observable and distortion absorbs it.

\inparagraph{Failure modes across capture regimes.} The results vary by capture regime.  Well-behaved perspective or mildly
distorted sequences leave little room for improvement, while distorted,
multi-camera, or globally coupled collections benefit more from the front-end.
KITTI-360 highlights a downstream limitation: accurate intrinsics and consistent
gravity can still be insufficient when global rotation or positioning fails.
Calibration, gravity consistency, rotation, and ATE therefore expose
complementary failure modes rather than a single source of error.

\section{Discussion and Limitations}
\label{sec:discussion}

\inparagraph{What gravity contributes.} Gravity removes pitch and roll, reducing the rotational degrees of freedom that
can absorb calibration error, but does not make calibration observable alone.  The refined
calibration also helps SfM pipelines that do not use gravity.

\inparagraph{Where the front-end is useful.} The method is intended for collections in which camera identity is known more
reliably than camera parameters: old or stripped metadata, repeated images from
the same wide-angle lens, or a rig whose cameras use different optics.  Sharing
intrinsics within a group turns repeated observations from one physical camera
into calibration constraints.  Gravity predictions play a similar role for motion.  An
individual estimate may be noisy, but every incident image pair contributes to
its refinement.  Neither source is treated as ground truth.
Conversely, a well-calibrated perspective sequence with stable incremental
reconstruction leaves little room for improvement, as seen on TUM-VI and EuRoC
with COLMAP.

\inparagraph{Scope and limitations.} The intended inputs have usable overlap but unreliable metadata or inertial
measurements.  The projective stage fixes a representative of the gauge in
the radial camera model by holding focal scale constant.  The Euclidean upgrade
retains classical self-calibration degeneracies.  Forward motion weakens focal-scale observability, as in the
KITTI-360 driving sequences, weak baselines destabilize two-view focal
recovery, and central matches provide little constraint on peripheral distortion.  Median pooling and the learned fallback
provide some protection in these cases, but cannot make degenerate geometry
informative.

Calibration groups must be known and correct, and each group is assumed to use
a central radial camera with a common resolution and crop.  Splitting shared
intrinsics reduces evidence.  Merging distinct intrinsics forces a biased
compromise.  The polynomial model is fitted over the observed image domain and
is not claimed to remain injective under extrapolation.  We do not model
tangential distortion, rolling shutter, rig
extrinsics, long-track constraints, or 3D structure, and improved initialization
does not guarantee success in the downstream mapper.

\inparagraph{Interpreting downstream gains.} The downstream tables measure the joint effect of the quantities supplied to
each mapper.  Since ATE is conditional on successful registration, it may also
be computed on different camera subsets.  Calibration and gravity are reported
separately, but the SfM gains are not attributed to a single component.

\section{Conclusion}

Reliable calibration and gravity estimates are often unavailable in the
collections where global SfM is most attractive, yet biased pairwise geometry can corrupt
the global solve before bundle adjustment has a chance to repair it.  We
address this pre-reconstruction failure mode with a structure-free front-end
that enforces consistency among group-shared radial calibration, per-image
gravity directions, and pairwise motion before tracks or 3D points are built.  Its staged
projective-to-Euclidean formulation separates radial shape from focal scale
before joint pixel-domain refinement.  Across six datasets, the estimates
improve gravity consistency, achieve the lowest full-model calibration error on
five datasets, and initialize incremental, global, and gravity-aligned SfM.  This provides a practical initialization stage for SfM on weakly
calibrated collections.

\inparagraph{Acknowledgments}
This work was supported by the ERC Advanced Grant ``SIMULACRON'' (grant agreement
No. 884679), the DFG project CR 250/26-1 ``4D-YouTube'',
the GNI Project ``AI4Twinning'', and MCML.

\FloatBarrier
\clearpage

{
    \small
    \bibliographystyle{ieeenat_fullname}
    \bibliography{main}

\begin{thebibliography}{65}
\providecommand{\natexlab}[1]{#1}
\providecommand{\url}[1]{\texttt{#1}}
\expandafter\ifx\csname urlstyle\endcsname\relax
  \providecommand{\doi}[1]{doi: #1}\else
  \providecommand{\doi}{doi: \begingroup \urlstyle{rm}\Url}\fi

\bibitem[Brachmann et~al.(2024)Brachmann, Wynn, Chen, Cavallari, Monszpart,
  Turmukhambetov, and Prisacariu]{brachmann2024acezero}
Eric Brachmann, Jamie Wynn, Shuai Chen, Tommaso Cavallari, {\'A}ron Monszpart,
  Daniyar Turmukhambetov, and Victor~Adrian Prisacariu.
\newblock Scene coordinate reconstruction: Posing of image collections via
  incremental learning of a relocalizer.
\newblock In \emph{ECCV}, 2024.

\bibitem[Brynte et~al.(2024)Brynte, Iglesias, Olsson, and
  Kahl]{brynte2024gasfm}
Lucas Brynte, Jos{\'e}~Pedro Iglesias, Carl Olsson, and Fredrik Kahl.
\newblock Learning structure-from-motion with graph attention networks.
\newblock In \emph{CVPR}, pages 4808--4817, 2024.

\bibitem[Burri et~al.(2016)Burri, Nikolic, Gohl, Schneider, Rehder, Omari,
  Achtelik, and Siegwart]{euroc}
Michael Burri, Janosch Nikolic, Pascal Gohl, Thomas Schneider, Joern Rehder,
  Sammy Omari, Markus~W Achtelik, and Roland Siegwart.
\newblock The euroc micro aerial vehicle datasets.
\newblock \emph{The International Journal of Robotics Research}, 2016.

\bibitem[Byrod et~al.(2008)Byrod, Kukelova, Josephson, Pajdla, and
  Astrom]{Byrod2008F9}
Martin Byrod, Zuzana Kukelova, Klas Josephson, Tomas Pajdla, and Kalle Astrom.
\newblock Fast and robust numerical solutions to minimal problems for cameras
  with radial distortion.
\newblock In \emph{2008 IEEE Conference on Computer Vision and Pattern
  Recognition}, pages 1--8, 2008.

\bibitem[Cabon et~al.(2025)Cabon, Stoffl, Antsfeld, Csurka, Chidlovskii,
  Revaud, and Leroy]{cabon2025mustr}
Yohann Cabon, Lucas Stoffl, Leonid Antsfeld, Gabriela Csurka, Boris
  Chidlovskii, Jerome Revaud, and Vincent Leroy.
\newblock {MUSt3R}: Multi-view network for stereo 3d reconstruction.
\newblock In \emph{CVPR}, pages 1050--1060, 2025.

\bibitem[Dal~Cin et~al.(2025)Dal~Cin, Dikov, Ju, and
  Ghafoorian]{dalcin2025anymap}
Andrea~Porfiri Dal~Cin, Georgi Dikov, Jihong Ju, and Mohsen Ghafoorian.
\newblock {AnyMap}: Learning a general camera model for structure-from-motion
  with unknown distortion in dynamic scenes.
\newblock In \emph{CVPR}, pages 16674--16684, 2025.

\bibitem[Ding et~al.(2021)Ding, Barath, Yang, Kong, and
  Kukelova]{ding2021gravity}
Yaqing Ding, Daniel Barath, Jian Yang, Hui Kong, and Zuzana Kukelova.
\newblock Globally optimal relative pose estimation with gravity prior.
\newblock In \emph{CVPR}, pages 394--403, 2021.

\bibitem[Ding et~al.(2022)Ding, Barath, Yang, and Kukelova]{ding2022smartphone}
Yaqing Ding, Daniel Barath, Jian Yang, and Zuzana Kukelova.
\newblock Relative pose from a calibrated and an uncalibrated smartphone image.
\newblock In \emph{CVPR}, pages 12766--12775, 2022.

\bibitem[Dong et~al.(2025)Dong, Wang, Liu, Cai, Fan, Kannala, and
  Yang]{dong2025reloc3r}
Siyan Dong, Shuzhe Wang, Shaohui Liu, Lulu Cai, Qingnan Fan, Juho Kannala, and
  Yanchao Yang.
\newblock {Reloc3R}: Large-scale training of relative camera pose regression
  for generalizable, fast, and accurate visual localization.
\newblock In \emph{CVPR}, pages 16739--16752, 2025.

\bibitem[Elflein et~al.(2025)Elflein, Zhou, and
  Leal-Taix{\'e}]{elflein2025light3r}
Sven Elflein, Qunjie Zhou, and Laura Leal-Taix{\'e}.
\newblock {Light3R-SfM}: Towards feed-forward structure-from-motion.
\newblock In \emph{CVPR}, pages 16774--16784, 2025.

\bibitem[Fitzgibbon(2001)]{fitzgibbon2001simultaneous}
Andrew~W. Fitzgibbon.
\newblock Simultaneous linear estimation of multiple view geometry and lens
  distortion.
\newblock In \emph{Proc. of Conference on Computer Vision and Pattern
  Recognition (CVPR)}, 2001.

\bibitem[Gunes et~al.(2025)Gunes, Turkulainen, Ren, Solin, Kannala, and
  Rahtu]{fiord}
Ulas Gunes, Matias Turkulainen, Xuqian Ren, Arno Solin, Juho Kannala, and Esa
  Rahtu.
\newblock Fiord: A fisheye indoor-outdoor dataset with lidar ground truth for
  3d scene reconstruction and benchmarking.
\newblock In \emph{SCIA}, 2025.

\bibitem[Hagemann et~al.(2023)Hagemann, Knorr, and
  Stiller]{hagemann2023droidCalib}
Annika Hagemann, Moritz Knorr, and Christoph Stiller.
\newblock Deep geometry-aware camera self-calibration from video.
\newblock In \emph{Proc. of International Conference on Computer Vision
  (ICCV)}, 2023.

\bibitem[Hartley and Zisserman(2003)]{Hartley:2003:MVG:861369}
Richard Hartley and Andrew Zisserman.
\newblock \emph{Multiple View Geometry in Computer Vision}.
\newblock Cambridge University Press, 2 edition, 2003.

\bibitem[He et~al.(2024)He, Sun, Wang, Peng, Huang, Bao, and
  Zhou]{he2024detectorfree}
Xingyi He, Jiaming Sun, Yifan Wang, Sida Peng, Qixing Huang, Hujun Bao, and
  Xiaowei Zhou.
\newblock Detector-free structure from motion.
\newblock In \emph{CVPR}, pages 21594--21603, 2024.

\bibitem[Hruby et~al.(2023)Hruby, Korotynskiy, Duff, Oeding, Pollefeys, Pajdla,
  and Larsson]{hruby2023fourview}
Petr Hruby, Viktor Korotynskiy, Timothy Duff, Luke Oeding, Marc Pollefeys,
  Tomas Pajdla, and Viktor Larsson.
\newblock Four-view geometry with unknown radial distortion.
\newblock In \emph{CVPR}, pages 8990--9000, 2023.

\bibitem[Jang et~al.(2025)Jang, Weinzaepfel, Leroy, Agapito, and
  Revaud]{jang2025pow3r}
Wonbong Jang, Philippe Weinzaepfel, Vincent Leroy, Lourdes Agapito, and Jerome
  Revaud.
\newblock {Pow3R}: Empowering unconstrained 3d reconstruction with camera and
  scene priors.
\newblock In \emph{CVPR}, pages 1071--1081, 2025.

\bibitem[Jin et~al.(2023)Jin, Zhang, Hold-Geoffroy, Wang, Blackburn-Matzen,
  Sticha, and Fouhey]{jin2023perspective}
Linyi Jin, Jianming Zhang, Yannick Hold-Geoffroy, Oliver Wang, Kevin
  Blackburn-Matzen, Matthew Sticha, and David~F. Fouhey.
\newblock Perspective fields for single image camera calibration.
\newblock In \emph{CVPR}, pages 17307--17316, 2023.

\bibitem[Kalantari et~al.(2011)Kalantari, Hashemi, Jung, and
  Gu{\'e}don]{kalantari2011upright}
Mahzad Kalantari, Amir Hashemi, Franck Jung, and Jean-Pierre Gu{\'e}don.
\newblock A new solution to the relative orientation problem using only 3
  points and the vertical direction.
\newblock \emph{Journal of Mathematical Imaging and Vision}, 39\penalty0
  (3):\penalty0 259--268, 2011.

\bibitem[Kasten et~al.(2019)Kasten, Geifman, Galun, and Basri]{kasten2019gpsfm}
Yoni Kasten, Amnon Geifman, Meirav Galun, and Ronen Basri.
\newblock {GPSfM}: Global projective {SfM} using algebraic constraints on
  multi-view fundamental matrices.
\newblock In \emph{Proc. of Conference on Computer Vision and Pattern
  Recognition (CVPR)}, 2019.

\bibitem[Kocur et~al.(2024)Kocur, Kyselica, and Kukelova]{kocur2024robust}
Viktor Kocur, Daniel Kyselica, and Zuzana Kukelova.
\newblock Robust self-calibration of focal lengths from the fundamental matrix.
\newblock In \emph{CVPR}, pages 5220--5229, 2024.

\bibitem[Kukelova et~al.(2008)Kukelova, Bujnak, and Pajdla]{kukelova2008F9A}
Zuzana Kukelova, Martin Bujnak, and Tomas Pajdla.
\newblock Automatic generator of minimal problem solvers.
\newblock In \emph{Computer Vision -- ECCV 2008}, pages 302--315, Berlin,
  Heidelberg, 2008. Springer Berlin Heidelberg.

\bibitem[Kukelova et~al.(2015)Kukelova, Heller, Bujnak, Fitzgibbon, and
  Pajdla]{Kukelova2015F10}
Zuzana Kukelova, Jan Heller, Martin Bujnak, Andrew Fitzgibbon, and Tomas
  Pajdla.
\newblock Efficient solution to the epipolar geometry for radially distorted
  cameras.
\newblock In \emph{Proc. of International Conference on Computer Vision
  (ICCV)}, 2015.

\bibitem[Kukelova et~al.(2017)Kukelova, Kileel, Sturmfels, and
  Pajdla]{KukelovaKSP17}
Zuzana Kukelova, Joe Kileel, Bernd Sturmfels, and Tom{\'{a}}s Pajdla.
\newblock A clever elimination strategy for efficient minimal solvers.
\newblock \emph{CoRR}, abs/1703.05289, 2017.

\bibitem[Larsson and contributors(2020)]{larsson2020poselib}
Viktor Larsson and contributors.
\newblock {PoseLib}: Minimal solvers for camera pose estimation.
\newblock \url{https://github.com/PoseLib/PoseLib}, 2020.

\bibitem[Larsson et~al.(2020)Larsson, Zobernig, Taskin, and
  Pollefeys]{larsson2020calibration}
Viktor Larsson, Nicolas Zobernig, Kasim Taskin, and Marc Pollefeys.
\newblock Calibration-free structure-from-motion with calibrated radial
  trifocal tensors.
\newblock In \emph{Proc. of European Conference on Computer Vision (ECCV)},
  2020.

\bibitem[Lee and Yoo(2025)]{lee2025densesfm}
JongMin Lee and Sungjoo Yoo.
\newblock Dense-sfm: Structure from motion with dense consistent matching.
\newblock In \emph{CVPR}, pages 6404--6414, 2025.

\bibitem[Lee et~al.(2021)Lee, Go, Lee, Cho, Sung, and Kim]{lee2021ctrlc}
Jinwoo Lee, Hyunsung Go, Hyunjoon Lee, Sunghyun Cho, Minhyuk Sung, and Junho
  Kim.
\newblock {CTRL-C}: Camera calibration {TRansformer} with line-classification.
\newblock In \emph{ICCV}, pages 16228--16237, 2021.

\bibitem[Leroy et~al.(2024)Leroy, Cabon, and Revaud]{leroy2024mast3r}
Vincent Leroy, Yohann Cabon, and Jerome Revaud.
\newblock Grounding image matching in 3d with {MASt3R}.
\newblock In \emph{ECCV}, 2024.

\bibitem[Liao et~al.(2022)Liao, Xie, and Geiger]{kitti360}
Yiyi Liao, Jun Xie, and Andreas Geiger.
\newblock {KITTI}-360: A novel dataset and benchmarks for urban scene
  understanding in 2d and 3d.
\newblock \emph{Pattern Analysis and Machine Intelligence (PAMI)}, 2022.

\bibitem[Lindenberger et~al.(2021)Lindenberger, Sarlin, Larsson, and
  Pollefeys]{lindenberger2021pixsfm}
Philipp Lindenberger, Paul-Edouard Sarlin, Viktor Larsson, and Marc Pollefeys.
\newblock Pixel-perfect structure-from-motion with featuremetric refinement.
\newblock In \emph{ICCV}, pages 5987--5997, 2021.

\bibitem[Liu et~al.(2025)Liu, Dong, Wang, Yin, Yang, Fan, and
  Chen]{liu2025slam3r}
Yuzheng Liu, Siyan Dong, Shuzhe Wang, Yingda Yin, Yanchao Yang, Qingnan Fan,
  and Baoquan Chen.
\newblock {SLAM3R}: Real-time dense scene reconstruction from monocular {RGB}
  videos.
\newblock In \emph{CVPR}, pages 16651--16662, 2025.

\bibitem[L{\'o}pez-Antequera et~al.(2019)L{\'o}pez-Antequera, Mar{\'i},
  Gargallo, Kuang, Gonzalez-Jimenez, and Haro]{lopez2019deepcalib}
Manuel L{\'o}pez-Antequera, Roger Mar{\'i}, Pau Gargallo, Yubin Kuang, Javier
  Gonzalez-Jimenez, and Gloria Haro.
\newblock Deep single image camera calibration with radial distortion.
\newblock In \emph{CVPR}, pages 11817--11825, 2019.

\bibitem[Murai et~al.(2025)Murai, Dexheimer, and Davison]{murai2025mast3rslam}
Riku Murai, Eric Dexheimer, and Andrew~J. Davison.
\newblock {MASt3R-SLAM}: Real-time dense {SLAM} with 3d reconstruction priors.
\newblock In \emph{Proc. of Conference on Computer Vision and Pattern
  Recognition (CVPR)}, pages 16695--16705, 2025.

\bibitem[Nister(2004)]{1288525}
D. Nister.
\newblock An efficient solution to the five-point relative pose problem.
\newblock \emph{IEEE Transactions on Pattern Analysis and Machine
  Intelligence}, 26\penalty0 (6):\penalty0 756--770, 2004.

\bibitem[Pan et~al.(2024{\natexlab{a}})Pan, Barath, Pollefeys, and
  Sch\"{o}nberger]{pan2024glomap}
Linfei Pan, Daniel Barath, Marc Pollefeys, and Johannes~Lutz Sch\"{o}nberger.
\newblock {Global Structure-from-Motion Revisited}.
\newblock In \emph{European Conference on Computer Vision (ECCV)},
  2024{\natexlab{a}}.

\bibitem[Pan et~al.(2024{\natexlab{b}})Pan, Pollefeys, and
  Bar{\'a}th]{pan2024gravity}
Linfei Pan, Marc Pollefeys, and D{\'a}niel Bar{\'a}th.
\newblock Gravity-aligned rotation averaging with circular regression.
\newblock In \emph{European Conference on Computer Vision}, pages 97--116.
  Springer, 2024{\natexlab{b}}.

\bibitem[Pan et~al.(2026)Pan, Sch\"onberger, and Pollefeys]{pan2026gluemap}
Linfei Pan, Johannes~L. Sch\"onberger, and Marc Pollefeys.
\newblock Global structure-from-motion meets feedforward reconstruction.
\newblock In \emph{Proc. of Conference on Computer Vision and Pattern
  Recognition (CVPR)}, pages 21880--21890, 2026.

\bibitem[Pataki et~al.(2025)Pataki, Sarlin, Sch\"onberger, and
  Pollefeys]{pataki2025mpsfm}
Zador Pataki, Paul-Edouard Sarlin, Johannes~L. Sch\"onberger, and Marc
  Pollefeys.
\newblock {MP-SfM}: Monocular surface priors for robust structure-from-motion.
\newblock In \emph{Proc. of Conference on Computer Vision and Pattern
  Recognition (CVPR)}, pages 21891--21901, 2025.

\bibitem[Pataki et~al.(2026)Pataki, Sarlin, and Pollefeys]{pataki2026vidmap}
Zador Pataki, Paul-Edouard Sarlin, and Marc Pollefeys.
\newblock {VidMap}: Exploiting temporal structure for video-based
  structure-from-motion.
\newblock In \emph{Proc. of European Conference on Computer Vision (ECCV)},
  2026.

\bibitem[Rydell et~al.(2024)Rydell, Torres, and Larsson]{rydell2024revisiting}
Felix Rydell, Ang{\'e}lica Torres, and Viktor Larsson.
\newblock Revisiting sampson approximations for geometric estimation problems.
\newblock In \emph{2024 IEEE/CVF Conference on Computer Vision and Pattern
  Recognition (CVPR)}, pages 4990--4998. IEEE, 2024.

\bibitem[Sch\"{o}nberger and Frahm(2016)]{schoenberger2016sfm}
Johannes~Lutz Sch\"{o}nberger and Jan-Michael Frahm.
\newblock Structure-from-motion revisited.
\newblock In \emph{Conference on Computer Vision and Pattern Recognition
  (CVPR)}, 2016.

\bibitem[Sch\"ops et~al.(2017)Sch\"ops, Sch\"onberger, Galliani, Sattler,
  Schindler, Pollefeys, and Geiger]{eth3d}
Thomas Sch\"ops, Johannes~Lutz Sch\"onberger, Silvano Galliani, Torsten
  Sattler, Konrad Schindler, Marc Pollefeys, and Andreas Geiger.
\newblock A multi-view stereo benchmark with high-resolution images and
  multi-camera videos.
\newblock In \emph{Proc. of Conference on Computer Vision and Pattern
  Recognition (CVPR)}, pages 3260--3269, 2017.

\bibitem[Schubert et~al.(2018)Schubert, Goll, Demmel, Usenko, Stueckler, and
  Cremers]{tumvi}
D. Schubert, T. Goll, N. Demmel, V. Usenko, J. Stueckler, and D. Cremers.
\newblock The tum vi benchmark for evaluating visual-inertial odometry.
\newblock In \emph{International Conference on Intelligent Robots and Systems
  (IROS)}, 2018.

\bibitem[Sinitsyn et~al.(2025)Sinitsyn, H{\"a}renstam-Nielsen, and
  Cremers]{sinitsyn2025prada}
Daniil Sinitsyn, Linus H{\"a}renstam-Nielsen, and Daniel Cremers.
\newblock {PRaDA}: Projective radial distortion averaging.
\newblock In \emph{2025 IEEE/CVF Conference on Computer Vision and Pattern
  Recognition (CVPR)}, pages 21902--21912. IEEE, 2025.

\bibitem[Smith et~al.(2025)Smith, Charatan, Tewari, and
  Sitzmann]{smith2025flowmap}
Cameron Smith, David Charatan, Ayush Tewari, and Vincent Sitzmann.
\newblock {FlowMap}: High-quality camera poses, intrinsics, and depth via
  gradient descent.
\newblock In \emph{3DV}, 2025.

\bibitem[Solonets et~al.(2026)Solonets, Sinitsyn, and
  Cremers]{solonets2026global}
Sergei Solonets, Daniil Sinitsyn, and Daniel Cremers.
\newblock Global focal and radial distortion averaging from radial fundamental
  matrices for robust self-calibration.
\newblock In \emph{WACV}, pages 4777--4786, 2026.

\bibitem[Sturm et~al.(2012)Sturm, Burgard, and Cremers]{sturm2012evaluating}
J{\"u}rgen Sturm, Wolfram Burgard, and Daniel Cremers.
\newblock Evaluating egomotion and structure-from-motion approaches using the
  tum rgb-d benchmark.
\newblock In \emph{Proc. of the Workshop on Color-Depth Camera Fusion in
  Robotics at the IEEE/RJS International Conference on Intelligent Robot
  Systems (IROS)}, page~6, 2012.

\bibitem[Tang et~al.(2025)Tang, Fan, Wang, Xu, Ranjan, Schwing, and
  Yan]{tang2025mvdust3r}
Zhenggang Tang, Yuchen Fan, Dilin Wang, Hongyu Xu, Rakesh Ranjan, Alexander~G.
  Schwing, and Zhicheng Yan.
\newblock {MV-DUSt3R+}: Single-stage scene reconstruction from sparse views in
  2 seconds.
\newblock In \emph{CVPR}, pages 5283--5293, 2025.

\bibitem[Teed and Deng(2021)]{teed2021droidslam}
Zachary Teed and Jia Deng.
\newblock {DROID-SLAM}: Deep visual {SLAM} for monocular, stereo, and {RGB-D}
  cameras.
\newblock In \emph{Advances in neural information processing systems}, 2021.

\bibitem[Tirado-Gar{\'\i}n and Civera(2025)]{tirado2025anycalib}
Javier Tirado-Gar{\'\i}n and Javier Civera.
\newblock {AnyCalib}: On-manifold learning for model-agnostic single-view
  camera calibration.
\newblock In \emph{Proc. of International Conference on Computer Vision
  (ICCV)}, pages 8044--8055, 2025.

\bibitem[Tordoff and Murray(2004)]{tordoff2004impact}
Ben Tordoff and David~W. Murray.
\newblock The impact of radial distortion on the self-calibration of rotating
  cameras.
\newblock \emph{Computer Vision and Image Understanding}, 96\penalty0
  (1):\penalty0 17--34, 2004.

\bibitem[Torr and Zisserman(2000)]{torr2000mlesac}
Philip~HS Torr and Andrew Zisserman.
\newblock Mlesac: A new robust estimator with application to estimating image
  geometry.
\newblock \emph{Computer vision and image understanding}, 78\penalty0
  (1):\penalty0 138--156, 2000.

\bibitem[Veicht et~al.(2024)Veicht, Sarlin, Lindenberger, and
  Pollefeys]{veicht2024geocalib}
Alexander Veicht, Paul-Edouard Sarlin, Philipp Lindenberger, and Marc
  Pollefeys.
\newblock {GeoCalib: Learning Single-image Calibration with Geometric
  Optimization}.
\newblock In \emph{ECCV}, 2024.

\bibitem[Wang and Agapito(2025)]{wang2025spann3r}
Hengyi Wang and Lourdes Agapito.
\newblock 3d reconstruction with spatial memory.
\newblock In \emph{3DV}, pages 78--89, 2025.

\bibitem[Wang et~al.(2024{\natexlab{a}})Wang, Karaev, Rupprecht, and
  Novotny]{wang2024vggsfm}
Jianyuan Wang, Nikita Karaev, Christian Rupprecht, and David Novotny.
\newblock {VGGSfM}: Visual geometry grounded deep structure from motion.
\newblock In \emph{CVPR}, pages 21686--21697, 2024{\natexlab{a}}.

\bibitem[Wang et~al.(2025{\natexlab{a}})Wang, Chen, Karaev, Vedaldi, Rupprecht,
  and Novotny]{wang2025vggt}
Jianyuan Wang, Minghao Chen, Nikita Karaev, Andrea Vedaldi, Christian
  Rupprecht, and David Novotny.
\newblock {VGGT}: Visual geometry grounded transformer.
\newblock In \emph{CVPR}, pages 5294--5306, 2025{\natexlab{a}}.

\bibitem[Wang et~al.(2025{\natexlab{b}})Wang, Zhang, Holynski, Efros, and
  Kanazawa]{wang2025cut3r}
Qianqian Wang, Yifei Zhang, Aleksander Holynski, Alexei~A. Efros, and Angjoo
  Kanazawa.
\newblock Continuous 3d perception model with persistent state.
\newblock In \emph{CVPR}, pages 10510--10522, 2025{\natexlab{b}}.

\bibitem[Wang et~al.(2024{\natexlab{b}})Wang, Leroy, Cabon, Chidlovskii, and
  Revaud]{wang2024dust3r}
Shuzhe Wang, Vincent Leroy, Yohann Cabon, Boris Chidlovskii, and Jerome Revaud.
\newblock {DUSt3R}: Geometric 3d vision made easy.
\newblock In \emph{Proc. of Conference on Computer Vision and Pattern
  Recognition (CVPR)}, pages 20697--20709, 2024{\natexlab{b}}.

\bibitem[Wang et~al.(2025{\natexlab{c}})Wang, Pan, Pollefeys, and
  Larsson]{wang2025gensfm}
Yihan Wang, Linfei Pan, Marc Pollefeys, and Viktor Larsson.
\newblock Structure-from-motion with a non-parametric camera model.
\newblock In \emph{CVPR}, pages 1040--1049, 2025{\natexlab{c}}.

\bibitem[Wang et~al.(2026)Wang, Zhou, Zhu, Chang, Zhou, Li, Chen, Pang, Shen,
  and He]{wang2025pi3}
Yifan Wang, Jianjun Zhou, Haoyi Zhu, Wenzheng Chang, Yang Zhou, Zizun Li, Junyi
  Chen, Jiangmiao Pang, Chunhua Shen, and Tong He.
\newblock {$\pi^3$}: Permutation-equivariant visual geometry learning.
\newblock In \emph{Proc. of International Conference on Learning
  Representations (ICLR)}, 2026.

\bibitem[Wimbauer et~al.(2025)Wimbauer, Chen, Muhle, Rupprecht, and
  Cremers]{wimbauer2025anycam}
Felix Wimbauer, Weirong Chen, Dominik Muhle, Christian Rupprecht, and Daniel
  Cremers.
\newblock {AnyCam}: Learning to recover camera poses and intrinsics from casual
  videos.
\newblock In \emph{CVPR}, pages 16717--16727, 2025.

\bibitem[Yang et~al.(2025)Yang, Sax, Liang, Henaff, Tang, Cao, Chai, Meier, and
  Feiszli]{yang2025fast3r}
Jianing Yang, Alexander Sax, Kevin~J. Liang, Mikael Henaff, Hao Tang, Ang Cao,
  Joyce Chai, Franziska Meier, and Matt Feiszli.
\newblock {Fast3R}: Towards 3d reconstruction of 1000+ images in one forward
  pass.
\newblock In \emph{CVPR}, pages 21924--21935, 2025.

\bibitem[Yeshwanth et~al.(2023)Yeshwanth, Liu, Nie{\ss}ner, and Dai]{scannetpp}
Chandan Yeshwanth, Yueh-Cheng Liu, Matthias Nie{\ss}ner, and Angela Dai.
\newblock Scannet++: A high-fidelity dataset of 3d indoor scenes.
\newblock In \emph{Proceedings of the International Conference on Computer
  Vision ({ICCV})}, 2023.

\bibitem[Zhao et~al.(2025)Zhao, Lin, Tan, Zhang, Ramanan, and
  Tulsiani]{zhao2025diffusionsfm}
Qitao Zhao, Amy Lin, Jeff Tan, Jason~Y. Zhang, Deva Ramanan, and Shubham
  Tulsiani.
\newblock {DiffusionSfM}: Predicting structure and motion via ray origin and
  endpoint diffusion.
\newblock In \emph{CVPR}, pages 6317--6326, 2025.

\end{thebibliography}
}

\clearpage
\setcounter{page}{1}
\maketitlesupplementary

\section{Pairwise relative pose before and after refinement}
\label{sec:suppl_pairwise}
\Cref{tab:pairwise} isolates the front-end on the pairwise geometry: rotation
improves by $1.5$--$29\times$ and translation direction by $1.1$--$46\times$.
\begin{table}[t]
  \centering
  \footnotesize
  \caption{\textbf{Pairwise relative pose error} (degrees) before and after our
  refinement.  Median over scenes, mean below in grey.  \emph{GC prior} is the
  GeoCalib gravity alone; \emph{two-view} uses the GeoCalib calibration;
  \emph{ours} the refined calibration, gravity and yaw.  $800$ pairs per
  scene, $107$ scenes.  (f.)/(p.) are the fisheye and perspective ETH3D sets.}
  \label{tab:pairwise}
  \begin{tabular}{@{}lrrr|rr@{}}
    \toprule
    & \multicolumn{3}{c|}{Rotation} & \multicolumn{2}{c}{Translation dir.}\\
    \cmidrule(lr){2-4}\cmidrule(lr){5-6}
    Dataset & GC prior & two-view & ours & two-view & ours\\
    \midrule
    ScanNet++             & \makecell[r]{23.01\\[-1pt]\textcolor{gray}{\scriptsize 28.26}} & \makecell[r]{4.48\\[-1pt]\textcolor{gray}{\scriptsize 5.01}} & \makecell[r]{\textbf{0.22}\\[-1pt]\textcolor{gray}{\scriptsize 0.26}} & \makecell[r]{17.44\\[-1pt]\textcolor{gray}{\scriptsize 17.13}} & \makecell[r]{\textbf{1.41}\\[-1pt]\textcolor{gray}{\scriptsize 2.26}}\\
    ETH3D (f.)            & \makecell[r]{6.75\\[-1pt]\textcolor{gray}{\scriptsize 8.08}} & \makecell[r]{5.59\\[-1pt]\textcolor{gray}{\scriptsize 6.16}} & \makecell[r]{\textbf{2.97}\\[-1pt]\textcolor{gray}{\scriptsize 3.12}} & \makecell[r]{18.22\\[-1pt]\textcolor{gray}{\scriptsize 23.42}} & \makecell[r]{\textbf{4.08}\\[-1pt]\textcolor{gray}{\scriptsize 4.19}}\\
    TUM-VI                & \makecell[r]{39.73\\[-1pt]\textcolor{gray}{\scriptsize 37.58}} & \makecell[r]{13.14\\[-1pt]\textcolor{gray}{\scriptsize 13.10}} & \makecell[r]{\textbf{0.54}\\[-1pt]\textcolor{gray}{\scriptsize 0.54}} & \makecell[r]{29.82\\[-1pt]\textcolor{gray}{\scriptsize 30.02}} & \makecell[r]{\textbf{1.45}\\[-1pt]\textcolor{gray}{\scriptsize 1.92}}\\
    FIORD                 & \makecell[r]{32.16\\[-1pt]\textcolor{gray}{\scriptsize 30.05}} & \makecell[r]{13.52\\[-1pt]\textcolor{gray}{\scriptsize 12.42}} & \makecell[r]{\textbf{0.46}\\[-1pt]\textcolor{gray}{\scriptsize 1.55}} & \makecell[r]{19.48\\[-1pt]\textcolor{gray}{\scriptsize 22.01}} & \makecell[r]{\textbf{2.89}\\[-1pt]\textcolor{gray}{\scriptsize 3.62}}\\
    EuRoC                 & \makecell[r]{20.54\\[-1pt]\textcolor{gray}{\scriptsize 20.86}} & \makecell[r]{4.52\\[-1pt]\textcolor{gray}{\scriptsize 4.98}} & \makecell[r]{\textbf{0.90}\\[-1pt]\textcolor{gray}{\scriptsize 1.04}} & \makecell[r]{9.31\\[-1pt]\textcolor{gray}{\scriptsize 11.13}} & \makecell[r]{\textbf{2.58}\\[-1pt]\textcolor{gray}{\scriptsize 2.98}}\\
    ETH3D (p.)            & \makecell[r]{29.40\\[-1pt]\textcolor{gray}{\scriptsize 25.46}} & \makecell[r]{1.77\\[-1pt]\textcolor{gray}{\scriptsize 2.16}} & \makecell[r]{\textbf{0.12}\\[-1pt]\textcolor{gray}{\scriptsize 0.94}} & \makecell[r]{3.08\\[-1pt]\textcolor{gray}{\scriptsize 3.18}} & \makecell[r]{\textbf{0.55}\\[-1pt]\textcolor{gray}{\scriptsize 2.14}}\\
    KITTI-360             & \makecell[r]{2.62\\[-1pt]\textcolor{gray}{\scriptsize 2.67}} & \makecell[r]{2.58\\[-1pt]\textcolor{gray}{\scriptsize 2.64}} & \makecell[r]{\textbf{0.22}\\[-1pt]\textcolor{gray}{\scriptsize 0.24}} & \makecell[r]{56.66\\[-1pt]\textcolor{gray}{\scriptsize 61.35}} & \makecell[r]{\textbf{1.22}\\[-1pt]\textcolor{gray}{\scriptsize 1.27}}\\
    \bottomrule
  \end{tabular}
\end{table}

\section{Comparison to radial distortion averaging}
\label{sec:suppl_ra47}
\begin{table}[t]
  \centering
  \footnotesize
  \caption{\textbf{Calibration accuracy against~\cite{solonets2026global}.}  $e_{\rm cal}/e_{\rm dist}$ in pixels, median over the scenes of each dataset, under the protocol of \cref{tab:calib}.}
  \label{tab:ra47}
  \begin{tabular}{@{}l r@{\;/\;}l r@{\;/\;}l@{}}
    \toprule
    Dataset
    & \multicolumn{2}{c}{Ours}
    & \multicolumn{2}{c}{\cite{solonets2026global}} \\
    \midrule
    ScanNet++
    & \textbf{1.32} & \textbf{1.20}
    & 41.7 & 4.93 \\
    TUM-VI
    & \textbf{0.64} & \textbf{0.63}
    & 7.66 & 1.55 \\
    EuRoC
    & \textbf{1.84} & \textbf{1.84}
    & 14.9 & 12.2 \\
    KITTI-360
    & \textbf{6.47} & \textbf{5.29}
    & 73.4 & 18.0 \\
    FIORD
    & \textbf{10.1} & \textbf{8.78}
    & 189 & 44.4 \\
    ETH3D
    & \textbf{22.7} & \textbf{1.91}
    & 92.4 & 15.5 \\
    \bottomrule
  \end{tabular}
\end{table}

We additionally compare to the radial fundamental matrix averaging
of~\cite{solonets2026global} in \cref{tab:ra47}, under the calibration
protocol of \cref{tab:calib}.

Theoretically it is possible to extend~\cite{solonets2026global} to any number
of division coefficients.  While doing so we observed numerical and
optimization instabilities.  As the paper reports only $n{=}1$, we compare to
$n{=}1$.

\end{document}